\documentclass[journal]{IEEEtran}
\usepackage[T1]{fontenc}
\usepackage{amsmath,amssymb,graphicx,booktabs,array,tabularx,cite,url,balance}
\usepackage[hidelinks]{hyperref}
\title{A Unified Control and Traceable Evaluation Platform for Multi-UAV Simulation: Implementation and Layered Pilot Evaluation}
\author{Zhiyu~Chen \quad Rongpei~Tan \quad Bei~Xie \quad Yi~Zhang\textsuperscript{*}\\[0.4em]%
\small Guangzhou Maritime University\\[0.2em]%
\small \textsuperscript{*}Corresponding author: Yi~Zhang \quad Email: \href{mailto:yi.2.zhang@uconn.edu}{yi.2.zhang@uconn.edu}}
\hypersetup{pdftitle={A Unified Control and Traceable Evaluation Platform for Multi-UAV Simulation},pdfauthor={Zhiyu Chen; Rongpei Tan; Bei Xie; Yi Zhang}}
\begin{document}
\maketitle
\begin{abstract}
Multi-UAV simulation control requires consistent authority, command freshness, and execution evidence across interactive development and scripted experiments. We present a unified Python backend that combines device-scoped control, explicit source activation, execution-time validity checks, and request-to-execution tracing for three simulated vehicles. Development sessions and isolated fault experiments instantiate the same runtime and dynamics integration; experimental policy changes are restricted to a separate test profile. The evaluation distinguishes service acceptance, simulated control application, state delivery, and downstream presentation. A version-linked pilot bundle contains 59 automated runs. The 47 full-rule runs contain no oracle-flagged wrong execution or false rejection among 1,617 legal and 104 invalid protocol inputs, while targeted weakened-policy runs expose six wrong-execution events. A same-host endpoint script records 209 accepted motion requests with a client-side round-trip P95 of 35.271~ms. Separate Android, Unreal Engine, and synthetic-video observations establish component-level evidence. The audit also identifies recurring scheduler-protection transitions and incomplete yaw, retry, and visualization checks. The contribution is an implemented control-validity and tracing infrastructure with a bounded pilot evaluation; formal recovery trials and integrated phone-to-visualization validation remain open.
\end{abstract}
\section{Introduction}
Multi-UAV simulation control involves maintaining a valid relationship between an operator, a target vehicle, and the command currently being executed. A controller may disconnect while its last command remains queued; a newly selected input source may inherit an earlier deflection; and an HTTP acknowledgement may be mistaken for evidence of vehicle motion. With several clients and vehicles, these events require both explicit control rules and a trace that identifies where a command was accepted, rejected, or applied.

The problem addressed here is continuity between operational control and experimental evaluation. When a development service and its test runner assemble different execution paths, a successful test can leave the operational path unexamined. Conversely, an interface response or a complete log file can appear conclusive even when the intended control action or downstream display was never observed. The design objective is therefore to reuse the executable control path while preserving the boundaries of what each observation establishes.

We implement this objective in a three-vehicle simulation platform combining a Python dynamics backend, Android application interfaces, and Unreal Engine (UE) visualization components. Interactive sessions and scripted experiments instantiate one backend runtime. Device-scoped authority, source activation, and command validity are checked before simulated execution, while deliberately weakened policies remain restricted to an isolated test profile. Request, control-context, and state identifiers connect the service path to post-run assessment. Flight dynamics and stabilization use the existing RotorPy model and controller; the contribution concerns control validity and evidence continuity.

The paper makes three implementation-oriented contributions:
\begin{enumerate}
\item A unified multi-vehicle control pipeline combining device authorization, sessions and epochs, explicit source selection, neutral activation, and execution-time expiry checks.
\item A shared development and experiment runtime with bounded recording, request-to-execution correlation, and file-based assessment, keeping deliberately weakened policies outside ordinary operation.
\item A layered pilot evaluation that connects selected control mechanisms to adversarial scenarios and separates backend results from component observations and unmeasured end-to-end outcomes.
\end{enumerate}

The evaluated bundle contains 59 automated runs, including 47 full-rule runs with no oracle-flagged wrong execution or false rejection in the recorded cases. Targeted weakened configurations expose six wrong-execution events. A same-host application-endpoint script records a motion-request round-trip P95 of 35.271~ms. The audit also identifies recurring scheduler-protection transitions, incomplete test predicates, and an unresolved visualization interface. These findings support a concrete software outcome and identify the remaining validation work, without treating a scripted workload as completed phone--backend--UE operation.

\section{Related Work}
\subsection{Simulation and reusable UAV platforms}
RotorPy provides a Python multirotor simulation environment with six-degree-of-freedom dynamics, aerodynamic effects, actuator behavior, sensors, and wind models~\cite{rotorpy}. We reuse its default Crazyflie model and SE3 controller. Physical-model fidelity and basic flight stabilization are inherited dependencies of our implementation.

Flightmare separates rendering from physics~\cite{flightmare}, AirSim combines vehicle and environment models with rendering and software interfaces~\cite{airsim}, and RotorS provides a modular Gazebo-based MAV simulation framework~\cite{rotors}. Their modularity is an established basis for simulator development. Our evaluation instead examines whether application control and scripted experiments share an execution path and retain evidence of the same control-validity decisions.

RotorTM develops aerial-transportation and manipulation simulation, including hybrid load dynamics and simulation-to-physical comparisons~\cite{rotortm}. Agilicious integrates a reusable hardware/software flight platform and evaluates multiple control configurations, including command-to-actuation latency~\cite{agilicious}. These works illustrate that model fidelity, control-stack integration, and timing are distinct validation objects. Here, endpoint round-trip time describes a client/service exchange and cannot be compared directly with a measured actuator response. We do not evaluate new aircraft dynamics, payload manipulation, or physical flight.

\subsection{Multi-UAV coordination and evaluation artifacts}
RACER studies decentralized collaborative exploration with task allocation, planning, mechanism comparisons, and real-world multi-UAV experiments~\cite{racer}. That research objective differs from independent device-scoped control of three simulated vehicles. We distinguish vehicle concurrency from autonomous cooperation and organize the targeted policy comparisons around the mechanism and stimulus being tested. Our one-run scenario--policy cells remain exploratory rather than a repeated performance benchmark.

The EuRoC MAV datasets provide synchronized visual-inertial measurements, calibration information, and ground truth for evaluating aerial-robotics algorithms~\cite{euroc}. Their relevance here is the explicit relationship between observations and reference information. Our runtime traces identify software events and artifact provenance; they do not provide independently measured physical ground truth. Table~\ref{tab:positioning} locates the present work relative to these published evaluation objects without ranking simulator performance.

\begin{table*}[!t]
\centering\small
\caption{Research scope and evaluation object of selected journal references. The comparison describes published scope, not missing features or a head-to-head performance test.}
\label{tab:positioning}
\begin{tabularx}{\linewidth}{@{}>{\raggedright\arraybackslash}p{0.16\linewidth}>{\raggedright\arraybackslash}p{0.27\linewidth}>{\raggedright\arraybackslash}p{0.27\linewidth}>{\raggedright\arraybackslash}X@{}}
\toprule
Work & Main research object & Validation object & Boundary for this study \\
\midrule
RotorTM~\cite{rotortm} & Aerial manipulation simulation and hybrid dynamics & Simulated and physical system behavior & Inherited default dynamics here; no physical-fidelity comparison \\
Agilicious~\cite{agilicious} & Reusable agile-flight hardware/software stack & Flight configurations, tracking, and actuation latency & Service RTT here is not actuation latency \\
RACER~\cite{racer} & Decentralized multi-UAV exploration & Coordination mechanisms and team exploration & Independent control domains here; no cooperation-efficiency result \\
EuRoC~\cite{euroc} & Visual-inertial datasets and reference data & Sensor alignment, calibration, and ground truth & Software traces here; no external physical ground truth \\
Present work & Shared simulation-control runtime and tracing & Context validity, execution events, and pilot evidence & Scripted pilots; phone/UE integration remains unvalidated \\
\bottomrule
\end{tabularx}
\end{table*}

\subsection{Command validity and observation boundaries}
The MAVLink command protocol defines acknowledgements and retry behavior~\cite{mavlink}; PX4 offboard control requires a proof-of-life stream and specifies loss-related failsafe behavior~\cite{px4}. We do not implement either stack in the evaluated configuration. These references motivate separating command delivery, continued validity, and execution, particularly when an expired motion command would be unsafe to replay.

Server-Sent Events (SSE) defines an HTTP event stream~\cite{sse}, and rosbag2 provides ROS~2 recording and playback facilities~\cite{rosbag}. Receiving an event, displaying a frame, replaying messages, and re-executing a scenario are different operations. The present implementation records acquisition boundaries and classifies outputs as observations or pilot experiments; a complete stream or replay is not taken as evidence of downstream rendering or deterministic re-execution.

\section{Problem Formulation and Implemented Scope}
\subsection{Control requirements}
The project requires ordinary application, ring-controller, and voice inputs to use common control semantics. A valid request must identify its source and target and carry timing and sequence information. Device authorization, capability, ownership, runtime mode, and parameter checks precede motion execution. Only one continuous input source is effective within a vehicle's control domain. Source selection is explicitly initiated by the user, clears residual motion, and requires neutral activation. Stop and protective actions have priority over ordinary queued actions within their authorization scope.

Continuous inputs expire. Disconnect, invalid input, loss of authority, and protection events must prevent automatic restoration of the previous movement. Discrete actions require acknowledgement and duplicate-command handling. These requirements concern software control validity, not certified flight safety. Actual ring hardware, a speech-recognition component, and physical aircraft are not evaluated in the present data.

\subsection{Multi-vehicle and visualization scope}
The development baseline comprises three independent vehicle instances. Each has a unique identifier and its own dynamics, sensor configuration, controller state, and control context. A controller can observe the fleet while its write authority remains bound to an allowed device. This permits a single-vehicle operator to see other members without granting fleet-wide motion authority. Registration and group interfaces are available in the project, but the present evaluation concentrates on independent control domains rather than autonomous formation or allocation algorithms.

The backend exposes three-dimensional state and normalized control inputs. World positions and velocities use meters and meters per second. The project world convention is forward-positive $x$, left-positive $y$, and upward-positive $z$. Rendering in UE requires an explicit coordinate transformation, including unit conversion and any handedness change. This interface requirement should not be confused with a completed visual validation: the supplied UE scene and video tests were not connected to the backend in the evaluated run.

\section{System Architecture and Control Mechanisms}
\subsection{Runtime assembly}
\begin{figure*}[!t]
\centering
\includegraphics[width=\linewidth]{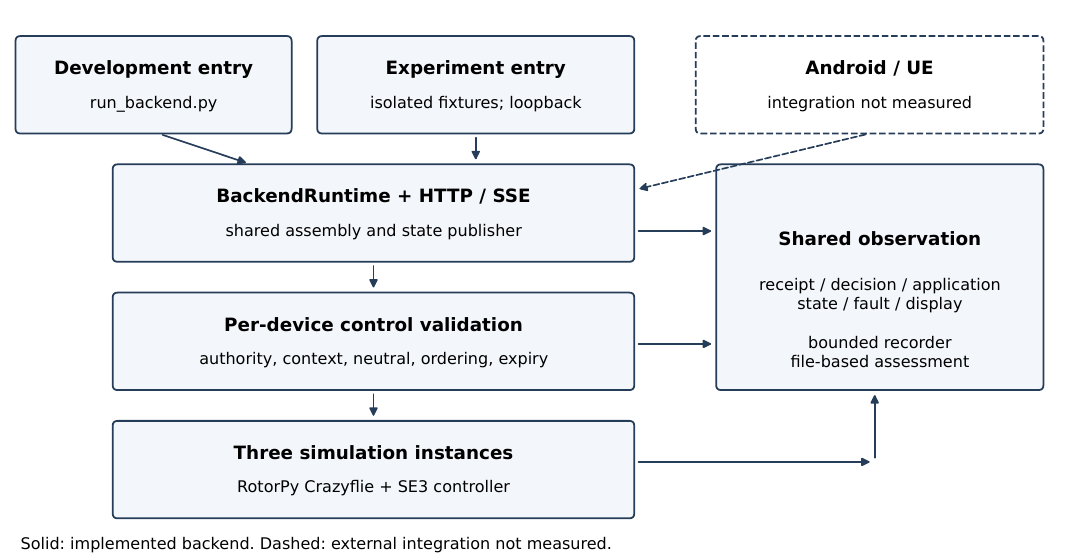}
\caption{Shared runtime and evaluation boundaries. Solid arrows denote the implemented backend execution and recording path. Dashed external connections indicate integration interfaces whose end-to-end operation was not measured in the supplied pilot. The isolated test profile adds declared fault fixtures; it does not replace the dynamics backend.}
\label{fig:architecture}
\end{figure*}

Figure~\ref{fig:architecture} shows the implemented backend boundary and the separately evaluated external components. The normal entry point, \texttt{run\_backend.py}, constructs \texttt{BackendRuntime}. Its experiment subcommand uses the same assembly and shared observation, recording, and analysis modules. The older experimental entry point remains a compatibility wrapper. The common implementation covers the default independent multi-vehicle mode; legacy service modes are not claimed to have identical observation coverage.

The normal runtime uses a \texttt{STANDARD} profile. Research variants and controlled queue delays belong to an \texttt{ISOLATED\_TEST} profile bound to loopback. A remote application cannot disable the protection rules through ordinary control requests. The full-rule experimental variant still follows the shared strict execution path. Thus code reuse is concrete, while the test profile's deliberate behavioral changes remain visible in its manifest.

\subsection{Identity, control epochs, and source activation}
A request is associated with a device identifier, authenticated source identity, session, member boot identifier, control epoch, and command sequence. These identifiers serve distinct purposes. A boot identifier separates member lifetimes; an epoch invalidates commands from a superseded control context; a session identifies an accepted interaction context; and a sequence orders commands within that context. A request identifier links one HTTP attempt to its trace. A discrete command identifier links repeated attempts for the same logical action. Neither identifier grants authority.

Let $q$ denote a continuous motion request for device $d$. Its execution validity can be summarized as
\begin{equation}
\begin{aligned}
 V(q,d,t)={}&A(q,d)\land P(q)\land C(q,d)\\
 &{}\land N(q,d)\land O(q,d)\land F(q,t),
\end{aligned}
 \label{eq:validity}
\end{equation}
where $A$ denotes authorization, $P$ parameter and capability checks, $C$ the current session/epoch/source context, $N$ neutral activation, $O$ admissible ordering and mode, and $F$ freshness at execution. Equation~\ref{eq:validity} describes the continuous-motion gate, not a claim that every safety action has identical preconditions. For example, authorized stop handling has its own rules and queue priority.

The source-selection sequence is explicit: select a source, clear prior motion, establish a pending neutral state, and activate the source after neutral confirmation. The project separates control phase from dynamics mode: a vehicle can be in a hold mode while no controller has activated a source. This distinction avoids treating ``observable'' as ``controllable.'' Automatic acquisition based solely on the latest arriving source is not the policy of the evaluated version.

\subsection{Freshness, stopping, and recovery}
The service computes a monotonic expiry deadline and checks it again before consumption. A request that was fresh when received may be invalid after waiting in a queue. The deadline is bounded by the supplied validity information and configured limits; the receiver's clock assumptions are retained in the evidence. The pilot's shared-host timestamps do not validate cross-machine clock alignment or a bound on phone-side generation age.

Input loss and invalidity invoke the existing protection policy rather than replaying previous movement. Resuming from protection requires an explicit fresh interaction according to the current control context. Boundary recovery also includes a safety margin: the evaluated configuration records a 0.05~m margin and a 0.05~m/s recovery-speed limit. These values are implementation parameters, not experimentally optimized constants. The current evidence does not establish every boundary's full enter/recover/no-relatch behavior.

Discrete-command caching distinguishes an identical logical retry from conflicting reuse of a command identifier. Reusing an identifier with a changed semantic payload can be rejected. Consequently, an HTTP~409 response alone cannot demonstrate successful idempotent replay. Actual response codes, payload identity, and execution events must be examined together.

\subsection{Execution observation and bounded recording}
The shared observer records HTTP receipt, routing, queuing, adjudication, core application events, and state sampling. Application events are emitted after the corresponding core call returns. A motion or stop application event therefore represents a software control action applied to the simulated core; it does not establish physical convergence or a frame displayed on another device.

Six streams capture inputs, decisions, applied events, states, faults, and display events. A bounded asynchronous recorder tracks submitted and written counts, dropped entries, shutdown status, and file hashes. Collection failures remain visible and participate in the runtime's existing protection behavior. Ordinary development records are classified as observations rather than automatically marked experiments. A file-based oracle assesses scripted runs from their stored inputs, decisions, application events, and declared conditions. It is separate from the HTTP acknowledgement path, but is project-maintained software rather than an externally certified oracle.

\section{Evaluation Method}
\subsection{Research questions and decision criteria}
The evaluation addresses three questions at distinct observation boundaries. \textbf{RQ1:} Under the selected adversarial stimuli, do epoch matching, neutral activation, and consumption-time expiry prevent invalid motion application? The relevant observations are queued-command context, adjudication, and core-consumption events, rather than HTTP acceptance alone.

\textbf{RQ2:} Which timing and state-delivery properties can the supplied records establish? Matched client attempts determine same-host round trips; the supplied SSE report describes an arrival stream. Neither supports a phone-generation-to-service or rendered-frame claim without the corresponding endpoint observations.

\textbf{RQ3:} Which gaps prevent an end-to-end or complete recovery conclusion? We inspect the whole recorded service lifetime, test predicates, and component connection boundaries. A nominal scenario pass is retained as a supplied verdict when its observations do not establish the claimed outcome. No unobserved stage is assigned zero delay or a successful verdict.

\subsection{Version and environment}
The primary dataset is a returned test bundle dated 5 December 2026. The analysis reads the supplied artifacts without rerunning their experiments. Its manifest contains 1,337 file checksums; every listed file matches. All 59 automated-run manifests record the same code/configuration fingerprint, beginning \texttt{a6e89005e55a}. Each run's six recorded streams also matches its stored hashes and written-row counts, with no collector drops reported. These checks establish internal consistency of the supplied artifacts, not independent authentication of the test operator or proof that every relevant event was instrumented.

The reported host is Windows~11 build~26200, an Intel Core i7-12800HX with 24 logical processors, and approximately 15.7~GB of memory. The returned environment identifies Python~3.13.14, RotorPy~3.0.0, NumPy~2.5.3, and SciPy~1.18.1. Host resource utilization is not used for conclusions because the recorded resource coverage is incomplete.

Three default RotorPy Crazyflie models use mass 0.03~kg and the inherited SE3 controller, with no experimentally identified physical-aircraft parameters. Simulation frequency is configured at 50~Hz and SSE publication at 25~Hz. The common input limit is 500~ms and the neutral dead zone is 0.08. The automated configuration records distinct initial positions, sensor seeds, and sensitivities. GNSS is disabled in that baseline; this paper therefore reports no GNSS accuracy result. Configuration frequency is always distinguished from measured delivery frequency.

\subsection{Layered workloads and denominators}
Table~\ref{tab:layers} separates the evidence layers. The 59 automated runs comprise two preflight runs, eight control-correctness cases, eight fault/recovery cases, 26 fault-condition cases, and 15 targeted mechanism comparisons. Each run is marked \texttt{PRETRIAL}; none has a locked formal protocol. They are heterogeneous scenario runs, not 59 interchangeable statistical repetitions.

\begin{table*}[!t]
\centering\small
\caption{Evidence layers and the limits of their interpretation.}
\label{tab:layers}
\begin{tabularx}{\linewidth}{@{}>{\raggedright\arraybackslash}p{0.18\linewidth}>{\raggedright\arraybackslash}p{0.25\linewidth}>{\raggedright\arraybackslash}X@{}}
\toprule
Layer & Available observations & Interpretation boundary \\
\midrule
Backend automation & 59 version-linked pilot runs & Scripted loopback clients; no phone or UE display \\
Endpoint probe & 307 HTTP attempts; 24 declared scenario passes & One script using APP endpoints; predicates audited separately \\
SSE observer & Summary of 1,501 events in 60.04~s & Three protected vehicles; raw arrival-time series not supplied \\
Android component & 30 JUnit XML files & Local component tests; no physical-phone interaction \\
UE scene & 7,926 profiler frame times & Standalone scene; no backend-driven fleet \\
Video component & Short probe and approximately 15-minute soak & Synthetic MJPEG source; not UE capture on a phone \\
\bottomrule
\end{tabularx}
\end{table*}

The oracle's legal and invalid counts include protocol actions such as session management and heartbeat traffic. They are not counts of independent motion trials. Wrong execution and false rejection are retained as scenario-level event counts under the oracle's definitions. We do not derive a population failure probability or a confidence interval from these correlated, deliberately constructed requests.

The targeted comparison uses B1 with all three mechanisms, B0 with all three disabled, and variants A1--A3 that respectively disable epoch matching, the neutral gate, and the execution-time expiry recheck. Each of three adversarial scenarios is run once for each variant. Scenario E3-A1 tests stale context, E3-A2 tests source activation without neutral entry, and E3-A3 introduces queue delay so that an input can expire after receipt. This small comparison probes mechanism relevance under the selected stimuli; it does not measure average operational reliability.

\subsection{Timing and outcome definitions}
For request $i$, let $g_i$ be client generation, $r_i$ server receipt, $a_i$ core application, $w_i$ response-write return, and $c_i$ matched client response receipt. Within a valid shared monotonic clock domain,
\begin{equation}
\begin{aligned}
 L_i^{\mathrm{client}}&=c_i-g_i,\\
 L_i^{\mathrm{apply}}&=a_i-r_i,\\
 L_i^{\mathrm{server}}&=w_i-r_i.
\end{aligned}
\end{equation}
These intervals are not interchangeable. The standalone endpoint probe starts its timer before the HTTP call and ends after response reading and JSON parsing, so its \texttt{elapsed\_ms} values are client-side round trips. Its stop scenario uses a slightly wider client-side timer. Neither measures a pure service processing interval.

Reported recomputed percentiles use nearest rank, $Q_p=x_{\lceil pN\rceil}$, on sorted observations. We keep accepted motion requests separate from rejected commands and state reads. The SSE summary is explicitly attributed to the supplied probe because its raw arrival timestamps are unavailable. Publication rate is not equated to Android rendering rate. Likewise, the short video probe's latency depends on its own same-host timestamp implementation and is not UE-to-phone latency.

\section{Results}
\subsection{Full-rule and weakened-policy runs}
Table~\ref{tab:variants} aggregates the stored verdicts. B1 contributes 47 runs, including the other 44 pilot runs and three targeted comparisons. Their oracle totals are 1,617 legal and 104 invalid protocol inputs, with zero flagged wrong execution, zero false rejection, and no missing-evidence entries. The logs contain 3,479 checked world-motion consumption events, which may include repeated consumption of an active command. They are not 3,479 independent command trials.

\begin{table*}[!t]
\centering\small
\caption{Stored oracle outcomes by policy across the supplied automated pilot. A1--A3 and B0 each appear only in the three targeted comparisons; B1 additionally includes the other 44 pilot runs.}
\label{tab:variants}
\begin{tabular}{@{}lrrrrrr@{}}
\toprule
Policy & Runs & Legal & Invalid & Wrong exec. & False reject. & Deviations \\
\midrule
B1 & 47 & 1617 & 104 & 0 & 0 & 0 \\
A1 & 3 & 11 & 3 & 1 & 0 & 1 \\
A2 & 3 & 11 & 3 & 1 & 0 & 1 \\
A3 & 3 & 11 & 3 & 1 & 0 & 1 \\
B0 & 3 & 11 & 3 & 3 & 0 & 3 \\
\bottomrule
\end{tabular}
\end{table*}

\begin{figure}[!t]
\centering\includegraphics[width=\linewidth]{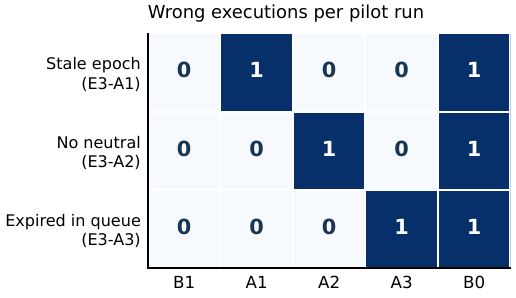}
\caption{Wrong-execution counts in the 15 targeted pilot comparisons. Each cell is one scenario--policy run, without independent repetitions. E3-A1, E3-A2, and E3-A3 target stale epochs, missing neutral activation, and expiry after queueing, respectively.}
\label{fig:ablation}
\end{figure}

Across all 59 runs, 53 verdicts are \texttt{PASS} and six are \texttt{DEVIATION}. Each individually weakened mechanism yields one wrong execution under its corresponding stimulus; B0 yields three across the three stimuli (Figure~\ref{fig:ablation}). The absence of deviations in non-targeted cells is retained. It indicates that these particular stimuli distinguish the mechanisms; it does not show that a disabled mechanism is generally harmless in other circumstances. Oracle error-list entries are diagnostic findings and can outnumber wrong-execution events, so the two counts must not be summed as the same outcome.

For RQ1, these results support the implemented checks under the selected context, activation, and queue-expiry stimuli. They do not establish full fault recovery: the E2 pilot does not complete every fault's strict observation, fresh acquisition, neutral activation, and new-intent recovery sequence. In-process service recreation is also not equivalent to terminating and restarting the backend process. Formal E2 execution remains outside this evidence.

\subsection{Application-endpoint probe and directional response}
The retained clean-start probe contains 307 HTTP attempts: 301 responses with status~200, four with status~409, and two with status~403. This total includes 61 GET state/capability reads and 246 POST actions. There are 212 motion-input POST attempts, of which 209 are accepted. The three rejected motion attempts exercise invalid authorization or context. The accepted motion requests have P50/P95/P99/max round trips of 16.108/35.271/38.865/41.154~ms. These measurements concern one same-host script and cannot establish the project's 100~ms phone-generated-input requirement.

\begin{figure}[!t]
\centering\includegraphics[width=\linewidth]{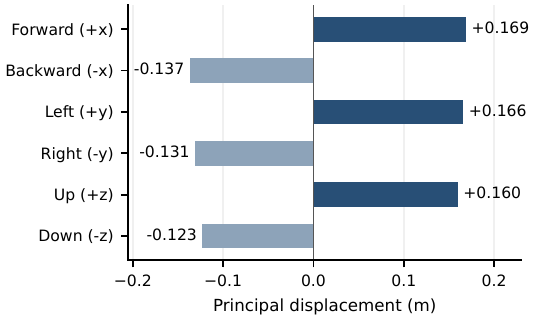}
\caption{Principal signed displacement from six sequential script-driven direction trials. Positive $x$, $y$, and $z$ mean forward, left, and up in the project world frame. Bars are individual observations; no uncertainty bars are inferred.}
\label{fig:axes}
\end{figure}

Six signed-axis trials move the first simulated vehicle in the expected world-axis directions (Figure~\ref{fig:axes}). The principal displacements are +0.169/-0.137~m in $x$, +0.166/-0.131~m in $y$, and +0.160/-0.123~m in $z$. These single trials demonstrate response direction under the script's normalized input and duration. They are not a calibrated velocity-tracking benchmark. Residual displacement on another axis reaches approximately 0.017~m, and sequential trials are not independent initial-condition experiments.

For one stop scenario, the operator's script reports approximately 19.8~ms from its client-side timer to acknowledgement. Its polling check reaches $|v_x|<0.08$~m/s after approximately 259.1~ms. The predicate concerns the $x$ component, not the three-dimensional speed norm; a roughly 100~ms polling interval limits temporal resolution. This is one observed response, not a stop-latency percentile.

The script declares 24 of 24 scenarios passed, but inspection finds insufficient predicates. The yaw trial records no initial or final yaw angle, so its pass cannot establish yaw response. The claimed duplicate-command retry sends the same command identifier with sequences 243 and 244. The server records \texttt{COMMAND\_ID\_REUSED} for the second attempt. This demonstrates rejection of conflicting reuse, not successful replay of an identical action. A release-related neutral request also returns \texttt{SOURCE\_NOT\_PENDING}, which the script does not treat as a separate failed scenario. These limitations prevent treating the declared total as 24 independently verified functional outcomes.

\subsection{SSE delivery and scheduler protection}
The supplied SSE summary records 1,501 events during 60.04~s, approximately 25.002~Hz. Its reported inter-event P50/P95/P99/max is 39.999/40.939/43.334/79.149~ms. It also records two duplicate state-sequence observations. All three members are observed in \texttt{PROTECTED} mode in that window. This is evidence of a continuing state stream during a protected-state observation, not a three-phone continuous-flight refresh measurement. Raw arrival timestamps are absent, so the reported gap statistics cannot be independently recomputed from this bundle.

More seriously, the first service record contains 49 \texttt{SCHEDULER\_STALL} control transitions, distributed as 6, 24, and 19 across vehicles 1--3. A subsequent service passes its short endpoint probe between approximately 18:06:19 and 18:06:36 local time. However, that service's longer \texttt{fleet\_events.jsonl} contains a further 15 stall-related transitions: three for vehicle~1, five for vehicle~2, and seven for vehicle~3. They occur after the short probe, beginning at 18:07:10. Thus the summary's ``zero after restart'' description applies at most to a limited earlier interval and cannot establish resolution over the recorded service lifetime.

The traces establish repeated protective transitions and interrupted operability. They do not expose sufficient per-transition scheduler-delay measurements to conclude that every transition was false, or to identify a single root cause. A guard-policy change proposed in a separate review branch is not present in the evaluated fingerprint. We therefore retain scheduler-protection stability as an unresolved operational issue rather than crediting an untested repair.

\subsection{Android and UE component evidence}
The supplied Android JUnit XML files contain 173 test cases: 165 passed, eight skipped, and no failures or errors. These are component-test results, not 173 successful phone interactions. The tested application build is identified separately from the backend fingerprint; no real-phone acquisition or rendering trace is present.

The standalone UE profile contains 7,926 numeric frame-time samples totaling 29.464~s. Nearest-rank P95 is 4.501~ms, but the full window includes one 1,288.426~ms frame. Following the tester's exclusion of the first 120 frames leaves 7,806 frames totaling 27.733~s, with P50/P95/P99/max of 3.475/4.500/5.100/6.869~ms. Aggregate throughput, computed as frame count divided by summed frame duration, is 281.47~frames/s in that trimmed window. This corrects the supplied approximately 287.9~frames/s label. The exclusion is descriptive and supplied by the tester; it was not a preregistered warmup rule. Neither window measures the backend-integrated scene.

The synthetic MJPEG short probe reports approximately 15.06~frames/s over 20.05~s. The soak records 895 monitoring rows over approximately 903.2~s, with capture near 30~frames/s and publication near 15~frames/s. Its cumulative counters reach 27,126 captured frames, 13,563 published frames, and 13,563 discarded frames (50\%). Zero recorded stream-stall or recovery events therefore must not be described as zero frame loss. The counters are compatible with rate reduction, but they do not measure network packet loss or prove why each frame was discarded. Both tests use a synthetic source and one connection, not UE capture streamed to an Android handset.

Static UE interface inspection additionally finds an unversioned default event path and unavailable cluster paths relative to the evaluated independent backend. Deployment-credential handling also requires revision before sharing the UE source. These findings explain why good standalone frame times do not establish completed backend-to-UE integration. Scene content, rendered direction, and same-screen three-vehicle agreement lack captured visual evidence in the bundle.

\section{Discussion and Threats to Validity}
\subsection{What the project output establishes}
The implemented shared runtime is a usable project output: development sessions and pilot scenarios traverse the same backend assembly and retain execution-level evidence. The targeted comparisons show the expected consequences of disabling three control-validity mechanisms under selected stimuli. Layered evaluation makes it possible to report successful backend checks without converting disconnected component measurements into a completed system claim.

RQ2 is supported at the same-host service boundary, while the phone and rendering intervals remain unmeasured. For RQ3, the remaining scheduler events and incomplete component connections leave the end-to-end evidence chain open.

The audit also demonstrates why test-predicate quality belongs in the research method. A nominal pass count can conceal a missing observation, as in the yaw case. A retry test can exercise identifier conflict rather than idempotent replay. A short interval without faults can coexist with later faults in the same service record. These are concrete findings of the current evaluation. Improving them requires stronger predicates and broader recording boundaries, not merely changing the paper's wording.

\subsection{Internal and measurement validity}
The full-rule cases, weakened-policy cases, and fault-condition cases have different workloads and denominators. Their aggregate percentages cannot be interpreted as comparative operational reliability. The weakened-policy comparison has one run per cell, and repeated control-consumption events are correlated. No significance test or general reliability estimate is justified.

The post-run oracle and runtime instrumentation are maintained by the same project. File hashes and matched row counts detect changes and collector inconsistencies within the supplied bundle, but they cannot detect an uninstrumented path by themselves. Independent observers and stronger negative controls remain desirable. Collection overhead is not isolated by this dataset.

Latency depends on the measurement endpoints, local parsing, polling cadence, operating-system scheduling, and workload. Loopback script RTT, backend write-return time, SSE arrival rate, UE frame time, and synthetic-video timestamps describe different intervals. Unavailable cross-clock and display measurements remain missing rather than being filled with zero. The protected-mode SSE observation and standalone UE profile cannot substantiate smooth HUD behavior during active remote flight.

\subsection{External validity and incomplete integration}
The study uses a single reported workstation and three default simulated vehicles. Real-aircraft parameters, ring hardware, voice-recognition hardware, wireless-phone operation, and human-subject usability have not been validated. Formation control, autonomous task allocation, GNSS accuracy, and physical safety are outside the results. The separate application and UE tests cover components, with an identified endpoint mismatch still blocking the integrated UE path.

The original four-group research plan remains only partly realized. Control-correctness and fault-condition pilots exist, along with targeted ablations. Formal repeated recovery trials, a complete concurrent-acquisition test, cold process restart, and an independent reproducibility study remain incomplete. No participant study was conducted. The paper presents current software and pilot evidence rather than claiming completion of those future experiments.

\subsection{Next validation steps}
The next iteration should first measure scheduler gaps and protection transitions with an unchanged workload and explicit process-lifetime boundaries, then compare any proposed guard revision through repeated matched runs. It should repair yaw and duplicate-command predicates and retain both original and revised test outputs. UE deployment should use the versioned routes and external credential configuration before attempting backend-driven visual tests. Finally, Android receipt and rendered-frame instrumentation should be aligned with backend run/request/state identifiers. These steps would enable a genuine phone--backend--UE evaluation with predeclared repetitions and clock assumptions.

\section{Conclusion}
We implemented a shared runtime for three-vehicle simulation control and execution-level observation, with isolated fault fixtures and file-based pilot assessment. The supplied full-rule runs contain no oracle-flagged wrong execution or false rejection under the recorded scenarios, while targeted policy weakening exposes six wrong-execution events. Same-host endpoint measurements and component tests provide additional, explicitly bounded evidence. The audit also identifies later scheduler-stall transitions, insufficient test predicates, and an unresolved UE interface mismatch. The platform is therefore a concrete software outcome with a traceable pilot evaluation; completed mobile/UE integration, formal recovery validation, and real-flight applicability remain future work.

\section*{Data and Software Availability}
The evaluated backend snapshot is identified by the recorded source-manifest SHA-256 prefix \texttt{a6e89005e55a}; its source and interface structure are summarized in the Appendix. Raw returned logs remain the source of the reported observations. Those logs, derived analysis files, and audit scripts are retained in a separate local evaluation package and are not included in the manuscript-source archive. A public, versioned release of the evaluated software and data snapshot has not yet been confirmed; no dataset DOI or public archival release is asserted.

\section*{Author Contributions}
Zhiyu Chen led the project concept and requirements, the backend development effort, and integration of the shared runtime with the experimental workflow. Chen coordinated the control-interface specification, multi-vehicle control rules, cross-team APP/UE tasks, experiment planning, evidence review, and manuscript preparation and revision. Application and visualization development and test-artifact preparation were collaborative team contributions. Yi Zhang provided academic supervision and guidance.

\section*{Declarations}
\noindent\textit{Funding:} No project-specific financial funding is reported for this work.\par\smallskip
\noindent\textit{Competing interests:} The authors declare no competing interests.\par

\section*{Acknowledgments}
The authors thank Yi Zhang, the supervisor and corresponding author, for academic guidance, the corresponding author's laboratory for general research-resource support, and all team members for their work on development, integration, and testing.

The authors used OpenAI Codex as an assistive tool for code drafting and inspection, analysis scripting, and manuscript and figure preparation (Abstract, Sections I--VIII and the Appendix; Figs.~1--3). The authors retain responsibility for the content.

\appendix[Implementation and Reproducibility]
This appendix connects the implemented backend, its external interfaces, and the evidence used in Sections V--VI. Tables~\ref{tab:modules}--\ref{tab:artifact-checks} provide a module map, an API summary, and an artifact-verification record. These indexes describe the evaluated software and the supplied pilot evidence; they do not add experimental runs or establish hardware acceptance.

\begin{table*}[!t]
\caption{Backend module map for the evaluated snapshot. Source paths are relative to the backend root. Selected entry points are shown; the project-local machine-readable index contains the full checked list.}
\label{tab:modules}
\centering\footnotesize
\begin{tabularx}{\textwidth}{@{}>{\raggedright\arraybackslash}p{0.33\textwidth}>{\raggedright\arraybackslash}p{0.25\textwidth}>{\raggedright\arraybackslash}X@{}}
\toprule
Module(s) & Selected entry points & Responsibility \\
\midrule
\path|run_backend.py|; \path|backend_runtime.py| & \path|main|; \path|BackendRuntime.start|, \path|close| & Common application entry, runtime assembly, service startup and shutdown. \\
\path|independent_server.py|; \path|independent_fleet.py|; \path|app_server.py| & \path|make_independent_server|; \path|authorize_write|; \path|SimulationService.execute|, \path|apply|, \path|expire| & HTTP/SSE service, device-scoped authorization, control context, queue consumption, and input expiry. \\
\path|core/simulation_core.py| & \path|SimulationCore.set_motion|, \path|step|, \path|boundary_recovery| & Three-dimensional reference handling, protection and recovery conditions, and RotorPy stepping. \\
\path|runtime_observation.py| & \path|ObservedCore.__getattr__|; \path|ObservedMember.execute|; \path|measured_handler| & Core-application and HTTP tracing, with run and request correlation. \\
\path|runtime_recording.py| & \path|Recorder.emit|, \path|integrity|; \path|source_fingerprint| & Bounded asynchronous streams, source fingerprints, written counts, and integrity output. \\
\path|runtime_analysis.py| & \path|summarize|; \path|distribution| & Shared event matching, timing distributions, and state-cadence summaries. \\
\path|experiments/runner.py|; \path|experiments/scenarios.py| & \path|run_one|; \path|Scenario.execute|; \path|ablation_epoch|, \path|ablation_neutral|, \path|ablation_expiry| & Pilot orchestration, declared scenario conditions, and targeted policy comparisons. \\
\path|experiments/laboratory.py|; \path|experiments/instrumentation.py| & \path|Laboratory.start|; \path|Policy.named|; \path|TracedMember.command_expired| & Isolated fixtures and explicitly selected research variants around the shared runtime. \\
\path|experiments/oracle.py| & \path|assess|; \path|check_motion_consumption| & File-based adjudication of decisions, actual consumption, priority, and fault evidence. \\
\path|test_backend_runtime.py|; \path|test_experiments.py| & Test modules & Regression coverage for runtime boundaries, tracing, and experimental infrastructure; file presence alone is not a passed-test result. \\
\bottomrule
\end{tabularx}
\end{table*}

\begin{table*}[!t]
\caption{Selected REST and SSE interfaces in the independent-mode contract. D denotes the device-scoped prefix defined in the text. The complete 30-entry catalog is retained in the project-local route CSV.}
\label{tab:api-index}
\centering\footnotesize
\begin{tabularx}{\textwidth}{@{}>{\raggedright\arraybackslash}p{0.36\textwidth}>{\raggedright\arraybackslash}p{0.08\textwidth}>{\raggedright\arraybackslash}X@{}}
\toprule
Route or route group & Method & Purpose and notable semantics \\
\midrule
\path|/api/health|; \path|/api/v1/capabilities| & GET & Service health, declared capabilities, and runtime-observation identifiers. \\
\path|/api/v1/devices|; \path|/api/v1/state| & GET & Device directory and the authorized fleet-state view. \\
\path|D/state|; \path|D/events| & GET & State snapshot or event stream for a specified member. \\
\path|/api/v1/events|; \path|/api/v1/ue/events| & GET & Fleet SSE and UE-oriented state streams; delivery is distinct from rendering. \\
\path|D/session|; \path|D/heartbeat| & POST & Open a control interaction and maintain its liveness under the configured rules. \\
\path|D/switch|; \path|D/adaptive-switch|; \path|D/neutral| & POST & Select a source and complete neutral activation. The adaptive entry follows the same validation boundary. \\
\path|D/input|; \path|D/control| & POST & Normalized axis input or explicit motion parameters, subject to context and expiry checks. \\
\path|D/stop|; \path|D/protect|; \path|D/resume| & POST & Authorized safety actions and explicit recovery. Acceptance does not imply instantaneous velocity convergence. \\
\path|D/cancel|; \path|D/disconnect| & POST & Cancel a discrete action or invalidate a disconnected interaction. \\
\path|D/commands/{source}/{command_id}| & GET & Inspect the recorded status of a discrete command under the applicable access checks. \\
\path|D/config| & POST & Update permitted control-configuration fields within configured limits. \\
\path|D/ring-event|; \path|D/voice-result|; \path|D/voice|; \path|D/confirm| & POST & Reserved input-adapter and confirmation interfaces; actual ring and speech hardware acceptance is not covered by this pilot. \\
\path|/api/v1/logs|; \path|/api/v1/logs/export| & GET & Query and export recorded logs. \\
\path|/api/v1/replay/frames|; \path|/api/v1/replay/export| & GET & Read or export recorded state frames; playback is distinct from re-execution. \\
\bottomrule
\end{tabularx}
\end{table*}

\begin{table*}[!t]
\caption{Contents and read-only verification of the supplied pilot artifacts. Recalculation does not represent a new experiment or a formal acceptance result.}
\label{tab:artifact-checks}
\centering\footnotesize
\begin{tabularx}{\textwidth}{@{}>{\raggedright\arraybackslash}p{0.21\textwidth}>{\raggedright\arraybackslash}p{0.37\textwidth}>{\raggedright\arraybackslash}X@{}}
\toprule
Artifact or check & Recomputed or recorded contents & Boundary \\
\midrule
Bundle checksum list & All 1,337 listed files match their supplied SHA-256 values. & Integrity of the received files, not independent authentication. \\
Automated stream records & All 59 runs' six streams match their stored hashes and written-row counts; collector records report zero drops. & Does not prove complete instrumentation. \\
Policy verdict files & B1: 47 runs, 1,617 legal and 104 invalid protocol inputs, no flagged wrong execution or false rejection; six wrong executions in weakened variants. & Heterogeneous pilots and correlated inputs, not repeated reliability trials. \\
Endpoint probe JSONL & 307 HTTP attempts; 209 accepted motion-input POST requests; accepted-motion RTT P95 35.271~ms. & Same-host script call/read/parse timing, not phone-to-service one-way latency. \\
SSE probe summary & Supplied report: 1,501 events in 60.04~s; three members observed in protected mode. & Raw arrival-time samples are absent, so the reported gaps cannot be independently recomputed. \\
Android XML files & 173 test-case nodes: 165 passed, eight skipped, no failures or errors. & Component tests, without phone-rendering evidence. \\
UE profiler CSV & 7,926 full-window samples; 7,806 after excluding the first 120; trimmed aggregate throughput 281.47~frames/s. & Standalone scene, with a tester-supplied warmup exclusion. \\
Synthetic-video monitor & 895 rows; cumulative capture/publication/discard counters 27,126/13,563/13,563. & One connection and synthetic source; discards are not network packet-loss measurements. \\
Implementation index & 16 source files match the evaluated manifest; 33 entry-point locations and 30 OpenAPI entries are cataloged. & New read-only source indexing, not additional route execution or test coverage. \\
\bottomrule
\end{tabularx}
\end{table*}

\subsection{Source Modules and Entry Points}
The module index was constructed by parsing the actual Python sources and comparing their file hashes with a recorded run manifest. All 16 indexed files match the evaluated snapshot with fingerprint prefix \texttt{a6e89005e55a}. The machine-readable index resolves 33 functions or methods to their source locations. The API catalog separately lists 30 method--path entries from the independent-mode OpenAPI contract. These are source and contract counts, not test-case counts.

Table~\ref{tab:modules} groups the implementation by responsibility. The simulation core delegates physical evolution and stabilization to the inherited RotorPy model and controller. The experimental assembly adds declared fixtures around the common runtime. It does not implement a second flight backend. Precise source hashes, symbols, and line locations are retained in \path|analysis/data/implementation_index.json| in the project-local evaluation package; line locations apply to that snapshot.

\subsection{External Interface Index}
Table~\ref{tab:api-index} summarizes the versioned interface surface. Let \texttt{D} abbreviate the device-scoped prefix \path|/api/v1/devices/{device_id}|. The catalog is derived from \path|openapi_independent.json| and the corresponding server and service modules; a listed route is not a claim of a completed physical-device test.

The request envelope distinguishes the authenticated source, target device, session, control epoch, sequence, and validity information. A request identifier correlates one transport attempt; a command identifier represents a discrete logical action. These identifiers have the meanings given in Section IV. Route descriptions do not grant permissions: a caller must still satisfy the implemented authorization and control-validity checks. The UE stream exposes state for visualization, while a rendered UE frame and phone display refresh require separate observation.

\subsection{Artifact Contents and Verification Boundaries}
Table~\ref{tab:artifact-checks} identifies the observations behind the main results and the checks performed on the returned files. Hash agreement and matched row counts establish internal artifact consistency. They do not authenticate experimental conduct, detect every uninstrumented path, or establish general reliability.

The project-local evaluation package retains \path|automated_runs.csv|, \path|ue_frame_time_ms.csv|, \path|video_soak_series.csv|, and \path|verified_facts.json| under \path|analysis/data/|, together with the module and route indexes. These paths identify local analysis files, not files distributed with the manuscript-source archive. Raw returned logs remain the primary source; no public dataset or versioned software release is inferred from this local package.

\subsection{Re-execution and Analysis Entry Points}
The following commands illustrate existing pilot entry points from the backend root in the configured Python environment. They create fresh run records. Without a locked formal protocol they remain pilot runs, and the incomplete formal E2 recovery workflow is not converted into a completed experiment by executing them.

\begin{quote}\footnotesize
\begin{verbatim}
python run_backend.py experiment preflight
python run_backend.py experiment matrix
python run_backend.py experiment ablation
\end{verbatim}
\end{quote}

Read-only recomputation uses the project-local audit script with an explicitly supplied original bundle. Figure generation uses the derived tables; neither operation fabricates replacement observations. The source-index builder separately checks module hashes and parses entry points. Full commands and input/output locations are recorded in the local reproducibility notes; the backend and analysis tools are separate from this manuscript-source archive.

UE aggregate throughput is computed as $1000N/\sum_j f_j$, where $f_j$ is frame time in milliseconds. Recomputed percentiles use nearest rank. Android counts come from individual XML test-case nodes, including skips. Endpoint timing distributions are grouped by method, action, and response status. The six-axis displacement and stop-poll results remain attributed to the supplied probe summary. These distinct boundaries prevent a supplied summary, a source index, or a replay from being mistaken for an independently repeated trial.

\balance


\begin{thebibliography}{99}
\bibitem{rotorpy} S.~Folk, J.~Paulos, and V.~Kumar, ``RotorPy: A Python-based multirotor simulator with aerodynamics for education and research,'' arXiv:2306.04485, 2023, doi: \href{https://doi.org/10.48550/arXiv.2306.04485}{10.48550/arXiv.2306.04485}.
\bibitem{flightmare} Y.~Song, S.~Naji, E.~Kaufmann, A.~Loquercio, and D.~Scaramuzza, ``Flightmare: A flexible quadrotor simulator,'' in \emph{Proc. Conf. Robot Learning}, PMLR, vol.~155, 2021, pp.~1147--1157. [Online]. Available: \url{https://proceedings.mlr.press/v155/song21a.html}
\bibitem{airsim} S.~Shah, D.~Dey, C.~Lovett, and A.~Kapoor, ``AirSim: High-fidelity visual and physical simulation for autonomous vehicles,'' in \emph{Field and Service Robotics}, Springer Proceedings in Advanced Robotics, vol.~5. Cham, Switzerland: Springer, 2018, pp.~621--635, doi: \href{https://doi.org/10.1007/978-3-319-67361-5_40}{10.1007/978-3-319-67361-5\_40}.
\bibitem{rotors} F.~Furrer, M.~Burri, M.~Achtelik, and R.~Siegwart, ``RotorS---A modular Gazebo MAV simulator framework,'' in \emph{Robot Operating System (ROS)}, Studies in Computational Intelligence, vol.~625. Cham, Switzerland: Springer, 2016, pp.~595--625, doi: \href{https://doi.org/10.1007/978-3-319-26054-9_23}{10.1007/978-3-319-26054-9\_23}.
\bibitem{rotortm} G.~Li, X.~Liu, and G.~Loianno, ``RotorTM: A flexible simulator for aerial transportation and manipulation,'' \emph{IEEE Trans. Robot.}, vol.~40, pp.~831--850, 2024, doi: \href{https://doi.org/10.1109/TRO.2023.3336320}{10.1109/TRO.2023.3336320}.
\bibitem{agilicious} P.~Foehn et~al., ``Agilicious: Open-source and open-hardware agile quadrotor for vision-based flight,'' \emph{Sci. Robot.}, vol.~7, no.~67, Art.~no.~eabl6259, 2022, doi: \href{https://doi.org/10.1126/scirobotics.abl6259}{10.1126/scirobotics.abl6259}.
\bibitem{racer} B.~Zhou, H.~Xu, and S.~Shen, ``RACER: Rapid collaborative exploration with a decentralized multi-UAV system,'' \emph{IEEE Trans. Robot.}, vol.~39, no.~3, pp.~1816--1835, 2023, doi: \href{https://doi.org/10.1109/TRO.2023.3236945}{10.1109/TRO.2023.3236945}.
\bibitem{euroc} M.~Burri et~al., ``The EuRoC micro aerial vehicle datasets,'' \emph{Int. J. Robot. Res.}, vol.~35, no.~10, pp.~1157--1163, 2016, doi: \href{https://doi.org/10.1177/0278364915620033}{10.1177/0278364915620033}.
\bibitem{mavlink} MAVLink, ``Command protocol.'' Accessed: Dec.~5, 2026. [Online]. Available: \url{https://mavlink.io/en/services/command.html}
\bibitem{px4} PX4, ``Offboard mode (generic/all frames),'' main-branch documentation. Accessed: Dec.~5, 2026. [Online]. Available: \url{https://docs.px4.io/main/en/flight_modes/offboard}
\bibitem{sse} WHATWG, ``HTML living standard, Sec.~9.2: Server-sent events.'' Accessed: Dec.~5, 2026. [Online]. Available: \url{https://html.spec.whatwg.org/multipage/server-sent-events.html}
\bibitem{rosbag} ROS~2 Project, ``rosbag2: Recording and playback documentation.'' Accessed: Dec.~5, 2026. [Online]. Available: \url{https://github.com/ros2/rosbag2}
\end{thebibliography}
\end{document}